\documentclass[11pt]{article}
\usepackage[letterpaper,margin=1in]{geometry}
\usepackage[T1]{fontenc}
\usepackage{lmodern}
\usepackage{microtype}
\usepackage{amsmath,amssymb}
\usepackage{graphicx}
\usepackage[round]{natbib}
\usepackage{url}
\usepackage{placeins}
\usepackage[font=small,labelfont=bf]{caption}
\usepackage[hidelinks]{hyperref}

\makeatletter
\newcommand{\floatconts}[3]{\def\fc@table{table}\begingroup\centering
  \ifx\@captype\fc@table #2\label{#1}\par\smallskip #3\else #3\par\smallskip #2\label{#1}\fi\par\endgroup}
\newcommand{\mr@list}[1]{\def\mr@i{0}\@for\mr@x:=#1\do{\edef\mr@i{\the\numexpr\mr@i+1}%
  \ifnum\mr@i=1 \else\ifnum\mr@i=\mr@n\relax\space and\space\else,\space\fi\fi\ref{\mr@x}}}
\newcommand{\mr@ref}[3]{\def\mr@n{0}\@for\mr@x:=#3\do{\edef\mr@n{\the\numexpr\mr@n+1}}%
  \ifnum\mr@n=1 #1~\ref{#3}\else #2~\mr@list{#3}\fi}
\DeclareRobustCommand{\tableref}[1]{\mr@ref{Table}{Tables}{#1}}
\DeclareRobustCommand{\figureref}[1]{\mr@ref{Figure}{Figures}{#1}}
\DeclareRobustCommand{\sectionref}[1]{\mr@ref{Section}{Sections}{#1}}
\DeclareRobustCommand{\appendixref}[1]{\mr@ref{Appendix}{Appendices}{#1}}
\makeatother
\DeclareRobustCommand{\equationref}[1]{Equation~(\ref{#1})}
\newenvironment{keywords}{\par\smallskip\noindent\textbf{Keywords:}\ }{\par}

\usepackage{booktabs}
\usepackage{capt-of}
\usepackage{array}
\usepackage[varqu]{zi4}
\usepackage{multirow}
\usepackage{xspace}
\usepackage{xcolor}
\usepackage{enumitem}
\ifdefined\qualmatch\endinput\fi
\makeatletter
\definecolor{qualink2}{HTML}{666666}
\definecolor{qualrule}{HTML}{C2C2C2}
\definecolor{qualfill}{HTML}{F4F4F2}
\definecolor{qualmatch}{HTML}{BFE7DC}
\definecolor{qualfalse}{HTML}{F2A0A0}
\definecolor{qualref}{HTML}{E7E7E7}
\definecolor{qualmatchedge}{HTML}{009E73}
\definecolor{qualfalseedge}{HTML}{CC3333}
\definecolor{qualrefedge}{HTML}{9A9A9A}
\newcommand*\qual@ht{.80em}
\newcommand*\qual@dp{.27em}
\newcommand*\qual@ov{.03em}
\newcommand*\qual@edgepenalty{150}
\newbox\qual@wordbox
\newif\ifqual@first
\newcommand\qual@hl[2]{%
  \leavevmode
  \begingroup
    \colorlet{qual@txt}{.}%
    \color{#1}%
    \qual@firsttrue
    \qual@words#2 \qual@end
  \endgroup}
\long\def\qual@words#1 #2\qual@end{%
  \qual@hyph#1-\qual@end
  \if\relax\detokenize{#2}\relax
    \expandafter\@gobble
  \else
    \expandafter\@firstofone
  \fi
  {\qual@gap{#2}\qual@words#2\qual@end}}
\long\def\qual@gap#1{%
  \ifqual@first\penalty\qual@edgepenalty\relax\else\qual@oneword#1\qual@end\fi
  \qual@firstfalse
  \qual@space}
\long\def\qual@oneword#1 #2\qual@end{\if\relax\detokenize{#2}\relax\penalty\qual@edgepenalty\relax\fi}
\long\def\qual@hyph#1-#2\qual@end{%
  \if\relax\detokenize{#2}\relax
    \qual@syl#1\-\qual@end
    \expandafter\@gobble
  \else
    \qual@syl#1-\-\qual@end
    \penalty\exhyphenpenalty
    \expandafter\@firstofone
  \fi
  {\qual@hyph#2\qual@end}}
\long\def\qual@syl#1\-#2\qual@end{%
  \if\relax\detokenize{#2}\relax
    \qual@box{#1}%
    \expandafter\@gobble
  \else
    \qual@box{#1}\discretionary{\qual@box{-}}{}{}%
    \expandafter\@firstofone
  \fi
  {\qual@syl#2\qual@end}}
\def\qual@box#1{%
  \setbox\qual@wordbox\hbox{{\color{qual@txt}#1}}%
  \rlap{\kern-\qual@ov\vrule\@width\dimexpr\wd\qual@wordbox+\qual@ov*2\relax\@height\qual@ht\@depth\qual@dp}%
  \box\qual@wordbox}
\def\qual@space{%
  \leaders\vrule\@height\qual@ht\@depth\qual@dp
  \hskip\ifdim\spaceskip=\z@\fontdimen2\font\@plus\fontdimen3\font\@minus\fontdimen4\font\else\spaceskip\fi\relax}
\newcommand\qualmatch[1]{\qual@hl{qualmatch}{#1}}
\newcommand\qualfalse[1]{\qual@hl{qualfalse}{#1}}
\newcommand\qualref[1]{\qual@hl{qualref}{#1}}
\newcommand\qualtier[1]{\kern.08em\smash{\raisebox{.75ex}{\normalfont\fontsize{7}{7}\selectfont #1}}}
\newcommand\qualmissed[1]{{\color{qualink2}\itshape #1}}

\newcommand\qualgap{{\color{qualink2}[\ldots]}}
\newcommand\qualtrimshort{{\color{qualink2}[\ldots{} other sections normal]}}
\newcommand\qualswatch[2]{%
  {\setlength\fboxsep{0pt}\setlength\fboxrule{.6pt}%
   \raisebox{-.2em}{\fcolorbox{#2}{#1}{\rule{0pt}{.9em}\rule{1.25em}{0pt}}}}}
\newlength\qualcolw
\newlength\qualgutter
\newcommand\qualsetup{%
  \scriptsize
  \setlength\qualcolw{\dimexpr(\linewidth-3\qualgutter)/4\relax}%
  \setlength\parindent{0pt}\setlength\parskip{0pt}}
\newbox\qual@figbox
\newcommand\qualfigure[1]{%
  \setbox\qual@figbox\hbox{\begin{minipage}{\linewidth}\qualsetup #1\end{minipage}}%
  \typeout{fig:qual body height: \the\dimexpr\ht\qual@figbox+\dp\qual@figbox\relax}%
  \box\qual@figbox}
\newcommand\qual@cellstyle{%
  \scriptsize
  \def\qual@edgepenalty{2500}%
  \rightskip\z@\@plus 3em\relax \spaceskip.3333em\relax \xspaceskip.3333em\relax
  \parfillskip\z@\@plus 1fil\relax \pretolerance\m@ne \tolerance 2000\relax \emergencystretch 1em\relax
  \hbadness 2000\relax
  \hyphenpenalty 200\relax \exhyphenpenalty 100\relax}
\newcommand\qualcell[1]{\begin{minipage}[t]{\qualcolw}\qual@cellstyle #1\end{minipage}}
\newbox\qual@rowbox
\newcommand\qualcells[4]{%
  \par\noindent
  \setbox\qual@rowbox\hbox to\linewidth{\qualcell{#1}\hfill\qualcell{#2}\hfill\qualcell{#3}\hfill\qualcell{#4}}%
  \typeout{fig:qual row cells: \the\dimexpr\ht\qual@rowbox+\dp\qual@rowbox\relax}%
  \box\qual@rowbox\par}

\newcommand\qualheadd[3]{%
  {\setlength\fboxsep{1.3pt}\colorbox{qualfill}{\parbox{\dimexpr\linewidth-2\fboxsep\relax}{%
    \strut\bfseries #1\hfill\mdseries #2\\\strut{\color{qualink2}#3}}}}\par\vspace{1.8pt}}
\newcommand\qualsec[1]{\textit{#1:}}
\newcommand\qualnote[1]{\par\vspace{2pt}#1}
\newcommand\qualrowlabel[2]{%
  \par\vspace{4pt}\noindent{\bfseries #1}\hspace{.6em}{\color{qualink2}\texttt{#2}}\hspace{.6em}%
  {\color{qualrule}\leaders\hrule\@height\dimexpr.5ex+.2pt\relax\@depth\dimexpr-.5ex+.2pt\relax\hfill\kern\z@}\par\vspace{2pt}}
\makeatother

\newcommand{\spectre}{SPECTRE\xspace}
\newcommand{\voxelfm}{VoxelFM\xspace}
\newcommand{\nv}{NV-Reason-CT\xspace}
\newcommand{\best}[1]{{\boldmath\bfseries #1}}

\title{Smaller, Cheaper, Faster: Small Language Models Are
Competent Chest CT Report Generators}

\author{Mahima Chaudhary\qquad Rushil Anirudh\qquad Jayaraman J. Thiagarajan\\[2pt]
  {\normalsize\texttt{\{mahchy, rushila, jayjt\}@amazon.com}}\\[4pt]
  Amazon AGI}
\date{}

\begin{document}

\maketitle

\begin{abstract}
Chest CT report generators are built around ever larger language models (LMs). A state-of-the-art system, \nv, uses a 4.2B LM that reads
every image token of the scan in its own sequence. We ask whether an LM of a few hundred million parameters
can match such a system, and what it gives up in report quality. We propose a compute-first design in which a small LM
reads a fine-tuned 3D CT encoder through cross-attention, trained by supervised fine-tuning and then reinforcement learning (RL) with group relative policy optimization (GRPO). We evaluate
four LMs from 0.1B to 0.6B parameters with RadMatch, a clinically tiered LLM judge that no model is trained on. With this
recipe and an off-the-shelf \spectre 3D CT encoder, our models match \nv on the headline metric of RadMatch, the significant-error rate (sER), with a different error profile: they state a third to a half fewer false significant findings and miss slightly more, and sER counts both alike. All four score a higher CRG, a label metric weighted by finding rarity. They need 4 to 8\% of the training GPU-hours, run 2 to 12 times faster, and the recipe transfers to a second encoder. A few hundred million parameters therefore suffice for chest CT report generation.
\end{abstract}


\section{Introduction}
\label{sec:intro}

\suppressfloats[t]%
\begin{figure}[t]
\floatconts{fig:method}
{\caption{Our design and its results against \nv. (a) A large vision--language model (VLM) such as \nv places the
13,824 image tokens of a scan in the sequence of its Qwen3.5-4B LM. Our LMs of 0.1 to 0.6B parameters read the same
tokens through cross-attention in every layer, so their sequence holds only the prompt and the report. (b) Our Gemma-3
model (0.27B, \spectre, GRPO) as a ratio to \nv on RadMatch errors per report, training GPU-hours and seconds per
report on one H200; $^{*}$\,estimated.}}
{\includegraphics[width=\linewidth]{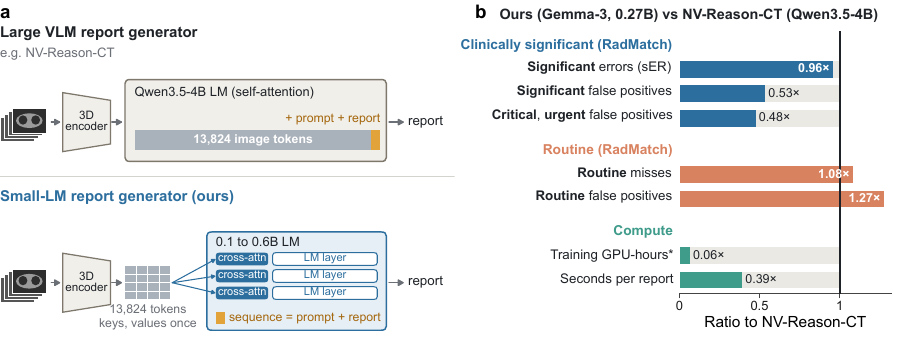}}
\end{figure}

Like general vision-language models, chest CT report generators have grown around ever larger language models (LMs),
today of 3B to 70B parameters (\sectionref{sec:related}). Most feed the image tokens into the LM sequence, so the LM
spends most of its compute on the image before it writes the report. In \nv~\citep{myronenko2026nvreasonct}, a
state-of-the-art system with public weights, reading its 13,824 image tokens takes 97\% of the compute of its 4.2B LM
(\appendixref{app:compute}), and training took 128 H100 GPUs. Yet the output is a structured report of about 300
tokens, which demands clinical precision and fluent report language.

A task this focused raises the question of whether either cost is necessary. We propose a design that avoids both. A
small LM of a few hundred million parameters writes the report and reads the image through cross-attention in every
layer, so the image tokens never enter its sequence, and it keeps the text interface of a pretrained LM for
instruction following. Earlier studies suggest that LM size matters less than the encoder, but they compare LMs of
1.7B parameters or more, or systems of far lower accuracy~\citep{shi2026uvlm,liang2026adaragct,suprijadi2026resolution}.
This paper therefore asks one question.

\begin{center}
\fcolorbox{gray!55}{gray!7}{\parbox{0.92\linewidth}{\centering\emph{Can an LM of a few hundred million parameters match
a state-of-the-art chest CT report generator, and what does it give up in report quality?}}}
\end{center}

We answer it with a two-stage training recipe. Four pretrained LMs of 82M to 0.6B parameters, from four families,
read the off-the-shelf 3D CT encoder \spectre~\citep{claessens2026spectre} and learn from 43k public CT-RATE
reports~\citep{hamamci2024ctrate}. Supervised fine-tuning (SFT) trains the encoder and the LM together to write
reports, and RL with group relative policy optimization~\citep[GRPO;][]{shao2024deepseekmath} then optimizes a reward for clinical fidelity to the scan
(\sectionref{sec:method}). We also test the recipe on a second, smaller encoder, \voxelfm~\citep{morenoaguado2026voxelfm}. Answering the question needs a metric that no model is trained on and that weighs errors by clinical consequence.
Standard metrics like CT F1 meets neither need. It counts every finding alike and is close to what both our reward and that of
\nv~\citep[Sec.~3.8]{myronenko2026nvreasonct} maximize. We therefore evaluate with RadMatch~\citep{corbiere2026radmatch},
the state-of-the-art metric suite for clinical report evaluation, which is shown to agree with radiologists on body CT more closely than any other automatic metric tested.

\noindent \textbf{Findings.} With the proposed recipe, small LMs match state-of-the-art systems on clinically significant errors.
All four decoders, down to the 82M DistilGPT-2, reach the sER of the 4.2B \nv, and no paired interval places any of them
above it (\appendixref{app:paired}). All small decoder choices score a higher CRG, a rarity-weighted label
metric~\citep{hamamci2025crg} (\tableref{tab:main}), and the recipe transfers to \voxelfm. GRPO is critical to achieve this result, since after SFT every decoder makes 8 to 16\% more significant
errors than \nv. Our models train with 4 to 8\% of the estimated GPU-hours of \nv and write a report 2 to 12 times
faster.

The small LMs reach this parity with a different error profile. On the significant tiers they state a third to a half
fewer false findings than \nv and miss slightly more (\sectionref{sec:errors}), and sER counts both alike. Over all tiers
\nv is more complete, and our models add routine mentions, mostly one stock CT-RATE sentence on millimetric nodules,
a documented template behavior~\citep{liu2019clinicallyaccurate,mayelasserre2026templatecollapse,corbiere2026radmatch}.
A few hundred million parameters therefore suffice; completeness is the gap that remains, and decoders this small make
experiments on report data and rewards cheap.

\paragraph{Contributions.}
\begin{enumerate}[nosep,leftmargin=1.4em,beginpenalty=10000]
\item \textbf{A compute-first report generator.} A small LM reads the 3D encoder through cross-attention, at 4 to 8\%
of the training GPU-hours and 8 to 11\% of the inference compute of a 4.2B system (\sectionref{sec:method}, \appendixref{app:compute}).
\item \textbf{A recipe that makes small LMs competitive.} SFT and GRPO bring LMs of 0.1B to 0.6B to parity with \nv
on sER, and the recipe transfers to a second encoder (\sectionref{sec:errors,sec:voxelfm}).
\item \textbf{A clinically tiered evaluation.} RadMatch shows a different error profile at equal sER: fewer
false significant findings than \nv and slightly more missed ones (\appendixref{app:radmatch}).
\end{enumerate}
\section{Related work}
\label{sec:related}

\paragraph{LM size in 3D CT report generation.}
Most 3D CT report generators place the image tokens in the sequence of an LM of 3B to 70B parameters~\citep[e.g.,][]{liu2024argus}, where they form
a primary computational bottleneck~\citep{suprijadi2026resolution}. Studies that vary the LM around a fixed encoder
mostly find small effects of size. A 70B LM brings no gain over an 8B one in AdaRAG-CT~\citep{liang2026adaragct}, LMs
of 7B to 70B differ little in CT-CHAT~\citep[Ext.~Data Fig.~6]{hamamci2024ctrate}, and LMs of 1.7B to 4B differ by 2.2 to 5.3 points of
report F1 while the encoder matters more~\citep{suprijadi2026resolution}. LMs below one billion parameters have been
tested only against weaker systems or among themselves. A 0.1B decoder trained from scratch reaches a CT-RATE F1 of 0.415, against 0.16 to 0.28 for Qwen3-4B~\citep{shi2026uvlm}, and
RAD3D-Prefix compares LMs from DistilGPT-2 to 1.6B parameters~\citep{sharma2026rad3dprefix}. A few studies favor scale,
as Argus gains from 3B to 70B~\citep{liu2024argus} and Reg2RG scores higher with LLaMA2-7B than with
GPT-2~\citep{chen2024reg2rg}. None of these works benchmarks small LMs with a state-of-the-art system such as
\nv~\citep{myronenko2026nvreasonct}.

\paragraph{Small decoders and post-training.}
Small dedicated decoders have a long record in report generation, from CT2Rep~\citep{hamamci2024ct2rep} and
CT-AGRG~\citep{dipiazza2024ctagrg} on CT-RATE to a warm-started DistilGPT-2 on
radiographs~\citep{nicolson2022cvt2distilgpt2}. Recent systems add clinical
signal after supervised training. Reinforcement learning with a label-based reward dates back to chest
radiographs~\citep{liu2019clinicallyaccurate}, and \nv uses GRPO~\citep{shao2024deepseekmath} with an F1 reward between
the findings it states and the reference findings. Other systems apply preference optimization to finding-first
reasoning~\citep{fang2026absteering}, state the findings before the report~\citep{lee2026perceptionreport}, or condition
on the findings of a separate classifier~\citep{wang2026dcppd}.

\paragraph{Clinical evaluation of reports.}
CT-RATE generators are mostly ranked by CT F1, the macro F1 over 18 findings read by a RadBERT
labeler~\citep{hamamci2024ctrate}, and by CRG, which weights the same labels by the rarity of abnormal
findings~\citep{hamamci2025crg}. Both ignore clinical significance and lie close to the label rewards that recent systems
optimize. The most recent RadMatch~\citep{corbiere2026radmatch} matches
the findings of a report to those of its reference and grades each error by clinical significance, and on body CT its
count of significant errors agrees with radiologists more closely than any other automatic metric tested.
\section{Method}
\label{sec:method}
\begin{figure}[t]
\floatconts{fig:pipeline}
{\caption{Training and evaluation. SFT trains one model (\figureref{fig:method}a) on findings-first targets with two
auxiliary losses (\equationref{eq:sft}); GRPO continues with the RadBERT-based reward of \equationref{eq:reward} and a
Kullback--Leibler (KL) penalty toward the SFT model; reports are scored with the finding list removed.}}
{\includegraphics[width=\linewidth]{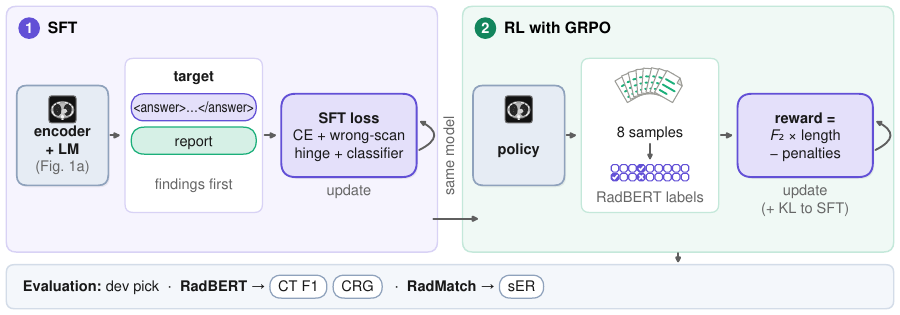}}
\end{figure}
\paragraph{Bridging the encoder and the LM.}
Our post-training recipe takes an existing 3D CT ViT encoder and a pretrained LM and joins them through cross-attention
(\figureref{fig:method}a). The encoder turns a chest CT volume into a $24^3$ grid of 13,824 tokens; a projector, a
two-layer MLP between two layer normalizations, maps each token to the LM width and adds a learned embedding of
its grid cell, so each token carries its position in the chest. A cross-attention sub-layer after every LM layer reads
all 13,824 projected tokens. It copies the attention geometry of its LM and starts from a zero output projection, so
training begins at the pretrained LM; DistilGPT-2 uses the cross-attention block built into GPT-2. The image tokens stay
outside the LM sequence, which holds only the prompt and the report, a few hundred tokens, and their keys and values
are computed once per report. The recipe trains every encoder and decoder weight in two stages, SFT and then GRPO
(\figureref{fig:pipeline}).

\paragraph{Supervised fine-tuning.}
SFT trains the joined model end to end (encoder learning rate $3\cdot10^{-5}$, layer-wise decay 0.9) and adds two
auxiliary terms to the token cross-entropy $\mathcal{L}_{\mathrm{CE}}$:
\begin{equation}
\begin{aligned}
\mathcal{L} &= \mathcal{L}_{\mathrm{CE}} + \lambda\,\mathcal{L}_{\mathrm{hinge}} + \mathcal{L}_{\mathrm{cls}},\\
\mathcal{L}_{\mathrm{hinge}} &= \mathbb{E}\,\Big[\, m - \frac{\mathrm{NLL}(y \mid x') - \mathrm{NLL}(y \mid x)}{\ell} \,\Big]_{+}.
\end{aligned}
\label{eq:sft}
\end{equation}
The \emph{wrong-scan hinge} ties each report to its own scan, since $\mathcal{L}_{\mathrm{CE}}$ alone rewards fluent template reports
that fit many scans: the report $y$ must be more likely under its own scan $x$ than under another patient's scan $x'$,
by $m = 0.10$ nats of negative log-likelihood (NLL) per target token ($\ell$ tokens), with $[z]_+ = \max(0, z)$ and
weight $\lambda = 0.3$.
The \emph{auxiliary classifier} predicts the 18 CT-RATE findings from the projected image tokens: 18 learned queries
read the tokens through one transformer block (cross-attention and a perceptron), and a linear readout per finding
gives the logits, trained with the binary cross-entropy $\mathcal{L}_{\mathrm{cls}}$. Its loss shapes the image features during SFT, and its
logits enter only that loss.

\paragraph{GRPO.}
This step continues from the SFT model (\figureref{fig:pipeline}) on a disjoint pool of 10K training reports. In each step, we sample 8 rollouts for each of 16 scans, normalize the rewards within each group, and apply the clipped policy-gradient objective with a Kullback--Leibler penalty toward the SFT model. The reward is the recall-weighted $F_2$ between the RadBERT findings
of the generated report and those of the scan, so a missed finding weighs four times a false one. Length, degeneration and extra-finding terms complete the reward (\appendixref{app:settings}):
\begin{equation}
\begin{aligned}
R(\hat y) &= \operatorname{clip}_{[0,1]}\!\Big[F_2(\hat Y, Y)\,q(\hat y) - d(\hat y)\Big] - \beta\,\bar e(\hat y),\\
F_2(\hat Y, Y) &= \frac{5\,\mathrm{TP}}{5\,\mathrm{TP} + 4\,\mathrm{FN} + \mathrm{FP}},
\end{aligned}
\label{eq:reward}
\end{equation}
where $F_2$ compares the RadBERT findings $\hat Y$ of the
report $\hat y$ with the scan's findings $Y$; $q(\hat y) \in [0,1]$ is 0 for empty or off-region text and otherwise
penalizes a length outside 0.7--1.5 times the reference; $d(\hat y)$ penalizes looping, template-copied and repetitive
text; and $\bar e(\hat y)$, weighted by $\beta = 0.15$, counts sentences asserting a finding beyond the reference's count plus
one, up to four (\appendixref{app:settings}).
\section{Experimental setup}
\label{sec:setup}

\paragraph{Data.}
Following standard practice, our experiments use CT-RATE~\citep{hamamci2024ctrate} for training and evals. SFT trains on 33,058 reports from 14,173 patients and GRPO on a disjoint pool of 10,001 reports from 4,326 patients, 43,059 training reports in all. The development split holds 500 further training reports, one per patient. The test set is the corrected CT-RATE v2 validation set used by \citet{myronenko2026nvreasonct}, in which 37 non-chest reconstructions were removed. The final evaluation set contains 3,002 reports from 1,304 patients.

\paragraph{Encoders and input.} Every model uses \spectre~\citep{claessens2026spectre}, a recent state-of-the-art 3D
CT encoder, unless stated otherwise; \sectionref{sec:voxelfm} tests the recipe with the smaller \voxelfm. Each scan is cut
to the chest box that the \nv processor selects, so every model sees the same region, and
resampled to the native grid of each encoder. \spectre is a 339M-parameter vision transformer (ViT) pretrained by
DINOv3-style self-distillation~\citep{simeoni2025dinov3}; we use its self-supervised checkpoint. It reads the box at $1\times1\times2$\,mm in 27 crops of $128\times128\times64$
voxels. \voxelfm~\citep{morenoaguado2026voxelfm} is a 110M-parameter ViT of 12 blocks and width 864, self-distilled with DINO~\citep{caron2021dino}, and reads the box at 8/7\,mm. Both encoders emit $24^3 = 13{,}824$ last-layer tokens per scan,
and neither saw CT-RATE validation or test scans during pretraining.

\paragraph{Decoders.}
The decoders are four pretrained LMs from four families, from 82M to 596M parameters: DistilGPT-2~\citep{radford2019gpt2,sanh2019distilbert},
Gemma-3-270M~\citep{gemmateam2025gemma3}, SmolLM2-360M~\citep{allal2025smollm2} and Qwen3-0.6B~\citep{yang2025qwen3}.

\paragraph{Target.}
Each target is the CT-RATE report restricted to the chest and rewritten into fixed sections (findings by organ, then an
impression), preceded by the list of the scan's CT-RATE findings, or ``none'' (\figureref{fig:pipeline}). The list is
removed before scoring, so every metric reads the prose.

\paragraph{Metrics.} We score every model with two label metrics and one held-out judge. The label metrics read the
same 18 findings that our SFT classifier, GRPO reward and checkpoint rule read. RadMatch reads the whole report and
enters no loss, reward or selection step, so it tests whether training on the labels yields clinically sound reports.
CT-RATE F1 is the most common metric for CT report generation, \textit{i.e.}, the macro F1 over the 18 findings
that the official RadBERT labeler~\citep{hamamci2024ctrate} reads from a report. CRG, also
widely reported~\citep{hamamci2025crg}, weights the same labels by how rare abnormal findings are. Both see a report only
through a set of RadBERT labels. In other words, they miss every other finding, size, location and severity of each finding, and its
clinical weight, and a text labeler is brittle to negation and uncertainty. RadMatch~\citep{corbiere2026radmatch}, a
recent LLM-judge metric, closes these gaps with a finding-by-finding breakdown via an ``auditable radiology report evaluation''. The judge matches generated and reference findings, labels each error as missed or false, and grades it as critical, urgent, notable or routine on the actionable-reporting tiers of the American College of Radiology. The headline metric, significant-error rate, sER, counts missed (sFN) and false (sFP) findings of the first three tiers per report; routine errors are reported beside it. On body CT this count agrees with radiologists more closely than any other automatic
metric tested~\citep{corbiere2026radmatch} and is hence the most relevant to patient care. We run RadMatch 0.3.9 (chest-CT prompt, Gemma-4-31B~\citep{gemmateam2026gemma4}
judge) on the chest findings.

\paragraph{Baselines.}
We compare with recent CT report generators built on LMs of 4B to 8B parameters, in two families. \emph{General vision--language models adapted to CT} read the volume as a
stack of 2D slices: InternVL3-8B~\citep{zhu2025internvl3} fine-tuned on CT-RATE, AbSteering~\citep{fang2026absteering},
which adds finding-first reasoning and direct preference optimization (DPO)~\citep{rafailov2023dpo} to the same model, and the decision-first
model of \citet{lee2026perceptionreport}, a fully fine-tuned Qwen3-VL-8B~\citep{bai2025qwen3vl} that answers the 18 findings before it writes
the report. Slicing a volume puts tens of thousands of image tokens into the LM sequence, an estimated 28k per volume for the decision-first model against the 13.8k our decoders cross-attend to, which slows these models at inference (\figureref{fig:size}b). \emph{LMs paired with a dedicated 3D CT encoder} are closest to our design: \nv~\citep{myronenko2026nvreasonct}
fine-tunes a 3D ViT with a 4B LM end to end, through instruction tuning, reasoning data and GRPO, and
DCP-PD~\citep{wang2026dcppd} prompts an 8B LM with the findings of a separate 3D classifier. We take each system's
published CT F1 and CRG, and we also run the released checkpoint of \nv, with the authors' inference code and greedy decoding, through our
own pipeline, which gives it RadMatch scores beside ours.

\paragraph{Protocols.}
Every test metric is a single read of the 3,002 test reports, and each configuration in \tableref{tab:main} is trained
once. All our rows and the \nv row marked $\dagger$ in \tableref{tab:main} use one scorer, and every comparison with \nv in
the text uses that row. For each GRPO run we report one checkpoint,
picked on the 500 development reports: among the checkpoints whose development CT F1 is within 0.005 of the run's best,
the earliest. We test each difference from \nv with a paired bootstrap over the 1,304 test patients
(2,000 resamples) and give its 95\% interval in the text (\appendixref{app:paired}).
\section{Results}
\label{sec:results}

\begin{table}[t]
\providecommand{\rt}[1]{\textcolor{gray}{#1}}%
\floatconts{tab:main}
{\caption{Test results on 3,002 CT-RATE reports.}}
{\small\setlength{\tabcolsep}{4.2pt}%
\resizebox{\linewidth}{!}{%
\begin{tabular}{@{}l r l cc ccc cc@{}}
\toprule
 & & & & & \multicolumn{5}{c}{RadMatch (held out from training)} \\
\cmidrule(l){6-10}
 & & & \multicolumn{2}{c}{Labels} & \multicolumn{3}{c}{Significant errors} & \multicolumn{2}{c}{\rt{Routine errors}} \\
\cmidrule(lr){4-5}\cmidrule(lr){6-8}\cmidrule(l){9-10}
Model & LM & Stage & CT F1\,$\uparrow$ & CRG\,$\uparrow$ & sER\,$\downarrow$ & FN\,$\downarrow$ & FP\,$\downarrow$ & \rt{FN\,$\downarrow$} & \rt{FP\,$\downarrow$} \\
\midrule
Ours ({\footnotesize DistilGPT-2}) & 0.1B & SFT & 0.573 & 0.518 & 1.538 & 1.221 & 0.317 & \rt{1.766} & \rt{0.615} \\
            &      & GRPO & 0.594 & 0.548 & 1.391 & \best{1.133} & 0.258 & \rt{1.717} & \rt{0.617} \\
\addlinespace[2.5pt]
Ours ({\footnotesize Gemma-3}) & 0.3B & SFT & 0.574 & 0.513 & 1.551 & 1.251 & 0.300 & \rt{1.770} & \rt{0.584} \\
            &      & GRPO & \best{0.607} & \best{0.563} & \best{1.363} & 1.155 & 0.208 & \rt{1.562} & \rt{0.763} \\
\addlinespace[2.5pt]
Ours ({\footnotesize SmolLM2}) & 0.4B & SFT & 0.539 & 0.496 & 1.656 & 1.251 & 0.404 & \rt{1.902} & \rt{0.465} \\
            &      & GRPO & 0.585 & 0.550 & 1.398 & 1.201 & \best{0.198} & \rt{1.707} & \rt{0.807} \\
\addlinespace[2.5pt]
Ours ({\footnotesize Qwen3}) & 0.6B & SFT & 0.585 & 0.523 & 1.556 & 1.192 & 0.364 & \rt{1.716} & \rt{0.799} \\
            &      & GRPO & 0.595 & 0.551 & 1.428 & 1.172 & 0.256 & \rt{1.556} & \rt{0.825} \\
\midrule
\multicolumn{10}{@{}l}{\textit{Vision--language models on 2D slices}} \\
InternVL3-8B & 7.6B & SFT & 0.389$^{*}$ & -- & -- & -- & -- & \rt{--} & \rt{--} \\
AbSteering & 7.6B & DPO & 0.477$^{*}$ & -- & -- & -- & -- & \rt{--} & \rt{--} \\
Decision-first & 8.2B & SFT & 0.628 & 0.560 & -- & -- & -- & \rt{--} & \rt{--} \\
\addlinespace[2.5pt]
\multicolumn{10}{@{}l}{\textit{LMs with a 3D CT encoder}} \\
DCP-PD & 8.0B & SFT & 0.603$^{*}$ & 0.556$^{*}$ & -- & -- & -- & \rt{--} & \rt{--} \\
\nv{} & 4.2B & GRPO & 0.592 & 0.514 & -- & -- & -- & \rt{--} & \rt{--} \\
NV-Reason-CT$^{\dagger}$                       & 4.2B & GRPO & 0.629 & 0.539 & 1.423 & 1.035 & 0.389 & \rt{1.443} & \rt{0.599} \\
\bottomrule
\end{tabular}}}
{\scriptsize LM: language-model parameters. Bold: best of our GRPO models outside the routine columns. Published values: InternVL3-8B and AbSteering~\citep{fang2026absteering}, Decision-first~\citep{lee2026perceptionreport}, DCP-PD~\citep{wang2026dcppd}, \nv~\citep{myronenko2026nvreasonct}. $^{*}$\,Original 3,039-volume test set. $^{\dagger}$\,Released checkpoint scored with our pipeline.\par}
\end{table}

\subsection{Small decoders match \nv on significant errors}
\label{sec:errors}
\tableref{tab:main} lists the main results on CT-RATE for our four small LMs (0.1B to 0.6B) after SFT and after GRPO; all use the \spectre 3D CT encoder. On sER, our headline metric, all four GRPO models are on par with \nv: no paired interval lies above zero, while every CT F1 interval lies below zero (\appendixref{app:paired}). On CT F1, \nv leads by two to four points, and the reason lies in which errors each metric counts. CT F1 weighs all 18 labels alike, so it penalizes our models for several phrases that are routine or inconsequential clinically according to RadMatch. The two systems also differ in their significant errors: \nv misses fewer findings and states more false ones, 0.39 per report against our 0.20 to 0.26, and sER counts both alike. All our four GRPO models also score a higher CRG than \nv.

The other baselines use LMs 13 to 100 times larger than ours. On CT F1 our GRPO models lie 11 to 22 points above the two InternVL3-8B generators, and the decision-first model of \citet{lee2026perceptionreport} leads them by two to four points, as \nv does.
\begin{figure}[t]
\floatconts{fig:size}
{\caption{Accuracy and cost of the small decoders. (a) CT F1 against sER for each decoder after SFT (open) and GRPO
(filled); the diamond and dashed line mark \nv. (b) Training GPU-hours (H100 equivalents) and seconds per report on
one H200; $\times$NV is the ratio to \nv, and $^{*}$ marks estimates (\appendixref{app:compute}).}}
{\begin{minipage}[c]{0.47\linewidth}
\centering{\footnotesize (a)}\\[1pt]
\includegraphics[width=\linewidth]{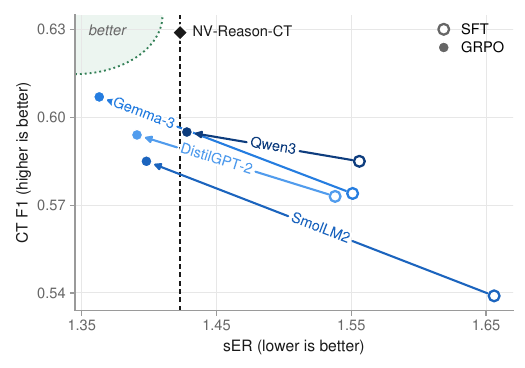}
\end{minipage}\hfill
\begin{minipage}[c]{0.50\linewidth}
\centering{\footnotesize (b)}\\[3pt]
{\small\setlength{\tabcolsep}{3pt}%
\resizebox{\linewidth}{!}{%
\begin{tabular}{l c rr rr}
\toprule
 & Param & \multicolumn{2}{c}{Training GPU-h} & \multicolumn{2}{c}{sec / report} \\
\cmidrule(lr){3-4}\cmidrule(lr){5-6}
System & (B) & total & $\times$NV & mean & $\times$NV \\
\midrule
Ours ({\footnotesize DistilGPT-2}) & 0.1 & 27 & 0.04 & 1.6 & 0.09 \\
Ours ({\footnotesize Gemma-3}) & 0.3 & 47 & 0.06 & 7.3 & 0.39 \\
Ours ({\footnotesize SmolLM2}) & 0.4 & 50 & 0.07 & 8.6 & 0.46 \\
Ours ({\footnotesize Qwen3}) & 0.6 & 61 & 0.08 & 9.4 & 0.50 \\
\midrule
\nv & 4.2 & 730$^{*}$ & 1 & 18.7 & 1 \\
Decision-first & 8.2 & 180$^{*}$ & 0.25 & 36$^{*}$ & 1.9 \\
\bottomrule
\end{tabular}}}
\end{minipage}}
\end{figure}

\subsection{GRPO lowers significant errors for every decoder}
\label{sec:rl}
After SFT every decoder makes 8 to 16\% more significant errors per report than \nv. GRPO cuts sER by 8 to 16\%, which brings three of
the four below \nv and Qwen3 to 0.4\% above it (\tableref{tab:main}, \figureref{fig:size}a). GRPO also raises recall and CT F1 for every decoder (as the reward is designed to bias toward higher recall), and as a result the models state more
findings per report than the reference reports do. Despite this, significant false findings fall for all
four small LMs, whereas routine false findings (deemed clinically inconsequential by RadMatch) rise by up to 0.34 per report (\tableref{tab:main}). We audit the Gemma-3 model, and find that the added false positives are hedged or minimal mentions (about 40\%), definite over-calls of routine findings (about 44\%) or labeler misreads (about 10\%), and RadMatch grades them as routine. \figureref{fig:qual} (\appendixref{app:examples}) sets our reports beside those of \nv with the grades of RadMatch.

\subsection{A fraction of the cost}
\label{sec:cost}

Our recipe with Gemma-3, the most accurate among the decoders we consider, runs a 0.27B LM, 16 times smaller than the 4.2B LM of \nv
(\figureref{fig:size}b). It learns from 13 times fewer examples, all public, and trains on one node of eight GPUs in
47 GPU-hours. Neither \nv nor the decision-first model of \citet{lee2026perceptionreport} reports training time; our conservative FLOP-based estimates put Gemma-3 at 6\% of the GPU-hours of \nv, \textit{i.e.}, 94\% cheaper to train, and a quarter of those of \citeauthor{lee2026perceptionreport}. On the same H200 GPU it writes a report in 7.3 seconds against 18.7 for \nv (2.6 times faster) and an estimated 36 for the decision-first model, which reads 2D slices (5 times faster). \appendixref{app:compute} gives memory and throughput for every decoder.

\subsection{Routine mentions and completeness}
\label{sec:routine}
Generated CT reports often add findings that the reference does not
state, across the field~\citep{corbiere2026radmatch}, and our decoders do so mainly through one stock CT-RATE sentence on
millimetric, sub-threshold nodules, which GRPO with the recall-weighted reward amplifies. RadMatch grades these mentions routine, so they add up to up to about 0.2 more routine false
findings per report over \nv, while \nv states more significant false findings
(\tableref{tab:main}); over all tiers the two make about as many false findings. About 45\% of scans hold a nodule, so
many of these mentions match a reference nodule, and RadMatch grades their size or location partial or incorrect. The
gap that remains is completeness. \nv misses 0.24 to 0.43 fewer findings per report over all tiers,
about half or more of them routine, and many lie outside the 18 labels our reward reads.
\subsection{The recipe transfers to a smaller encoder}
\label{sec:voxelfm}

We replace \spectre with \voxelfm~\citep{morenoaguado2026voxelfm}, an
encoder with 3$\times$ fewer parameters (110M against 339M), and train the same four decoders with the \spectre
settings, adjusting only the policy learning rates of SmolLM2 and Qwen3 (\appendixref{app:settings}). Its global attention over all 13,824 tokens puts its
forward pass at 10.97 TFLOPs per report, slightly above the 10.11 for the windowed \spectre (\appendixref{app:compute}).

\begin{figure}[t]
\floatconts{fig:voxelfm}
{\caption{DistilGPT-2 and Gemma-3 after GRPO with \spectre and the smaller \voxelfm; dashed line: \nv.}}
{\includegraphics[width=\linewidth]{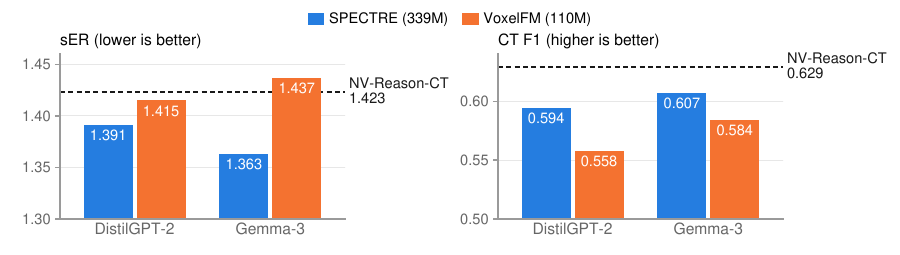}}
\end{figure}

Even with the smaller encoder, GRPO lowers sER and raises CT F1 with every decoder, as on \spectre, and brings DistilGPT-2, Gemma-3 and Qwen3 within 1\% of the sER of \nv (\figureref{fig:voxelfm}; all four decoders in \tableref{tab:sftrl}); SmolLM2, which GRPO barely moves, ends 14\%
above it. The smaller encoder costs label accuracy. With every decoder \voxelfm trails \spectre on CT F1, by 0.6 to
4.6 points after GRPO, and on sER by up to 5\% (16\% with SmolLM2), and \nv leads it on CT F1 by 4 to 9 points. The
loss arises in writing the report, since the auxiliary classifier reads the findings from either encoder at the same
AUC-ROC, to within 0.005, and the sER gap opens only in GRPO (\tableref{tab:sftrl}).
\section{Discussion and conclusion}
\label{sec:discussion}

We conclude that small LMs are competent chest CT report generators. With the proposed recipe, sub-billion LMs match the 4.2B \nv
on clinically significant errors at a small fraction of its cost (\tableref{tab:main}, \figureref{fig:size}b). The match holds on a held-out judge, which also grades each error by its clinical significance.

\paragraph{The two systems make different errors.} Three differences separate our generators from \nv, and each metric
weighs them differently. First, our decoders over-call common findings, most visibly through a stock CT-RATE sentence on
millimetric, sub-threshold nodules that the recall-weighted reward amplifies (\sectionref{sec:routine}).
CT F1 charges this sentence as a false label on every scan without a nodule; RadMatch grades it routine. Second, \nv
states more significant false findings, the errors RadMatch weighs as clinically consequential and CT F1 counts like any
other label. Third, \nv is more complete: over all tiers it misses fewer findings, about half or more of them routine
(\appendixref{app:radmatch}). On significant errors the second and third differences balance, since \nv misses fewer
findings and our decoders state fewer false ones; this is the parity that sER shows.

\paragraph{Data and reward can put small decoders ahead.} We hypothesize that more data and a clinically weighted
reward would make small LMs better still, since each addresses one of their two weaknesses. Across our sevenfold range, decoder size moves neither completeness nor significant errors (\figureref{fig:size}a, \appendixref{app:radmatch}). First, we hypothesize that data size drives report completeness. \nv learns from about 550k examples, 13 times our 43k public reports, drawn from three sources, one of them an internal NIH dataset that is not public. Second, the reward targets routine mentions. Ours scores 18 labels, and the references also give sizes, locations and findings beyond these labels that no reward term checks. Its recall weighting lowers significant errors and pays for that with routine mentions. Such mentions are common across the field: report corpora are templated, generators reproduce their frequent sentences~\citep{liu2019clinicallyaccurate,mayelasserre2026templatecollapse}, and
CT-CHAT also asserts frequent findings from priors~\citep[App.~F]{corbiere2026radmatch}.

\paragraph{Conclusion.} Small LMs trained with our SFT$\rightarrow$GRPO recipe match a state-of-the-art 4.2B system on the
errors that matter clinically, with a different error profile, at a small fraction of its cost. Larger open report data and clinically weighted
finding-level rewards are the next steps, and small decoders make each experiment cheap.

\FloatBarrier
\bibliographystyle{plainnat}
\bibliography{refs}

\clearpage
\appendix
\section{Training settings}
\label{app:settings}

All decoders share the encoders, data, target, losses and two-stage schedule of \sectionref{sec:method,sec:setup}; only
the learning rates and the LM dropout differ (\tableref{tab:app-sft,tab:app-rl}).

\begin{table}[htbp]
\floatconts{tab:app-sft}
{\caption{SFT settings per decoder, and the settings all decoders share.}}
{\footnotesize\setlength{\tabcolsep}{5pt}%
\setbox0=\hbox{Cross-attention, projector, position learning rate}\edef\sharedw{\the\dimexpr\linewidth-\wd0-2\tabcolsep\relax}%
\def\hh#1#2{\begin{tabular}[b]{@{}c@{}}#1\\#2\end{tabular}}%
\begin{tabular*}{\linewidth}{@{}l@{\extracolsep{\fill}}cccc@{}}
\toprule
 & DistilGPT-2 & \hh{Gemma-3-}{270M} & \hh{SmolLM2-}{360M} & \hh{Qwen3-}{0.6B} \\
\midrule
LM learning rate & $5\cdot10^{-4}$ & $5\cdot10^{-5}$ & $2\cdot10^{-5}$ & $3\cdot10^{-5}$ \\
Cross-attention, projector, position learning rate & $10^{-3}$ & $10^{-3}$ & $10^{-3}$ & $3\cdot10^{-4}$ \\
Dropout in the LM & as released & 0.1 & as released & 0.1 \\
Shared & \multicolumn{4}{p{\sharedw}@{}}{AdamW; encoder learning rate $3\cdot10^{-5}$ with layer-wise decay 0.9; 4
epochs; global batch 128; wrong-scan hinge $\lambda = 0.3$,
$m = 0.10$; classifier loss weight 1; greedy decoding with repeated 10-grams
blocked, at most 1,600 new tokens} \\
\bottomrule
\end{tabular*}}
\end{table}

\begin{table}[htbp]
\floatconts{tab:app-rl}
{\caption{GRPO settings of the runs in \tableref{tab:main,tab:sftrl}. Checkpoint $c_k$ is step $50k$, picked on the development
split.}}
{\footnotesize\setlength{\tabcolsep}{5pt}%
\begin{tabular}{@{}l l ccc@{}}
\toprule
Decoder & Reward & Policy learning rate & Steps & Checkpoint \\
\midrule
\multicolumn{5}{@{}l}{\emph{\spectre{}}} \\
DistilGPT-2 & F2, length, degeneration, extra findings & $3\cdot10^{-6}$ & 600 & $c_{7}$ \\
Gemma-3 & same & $5\cdot10^{-7}$ & 600 & $c_{11}$ \\
SmolLM2 & same & $3\cdot10^{-6}$ & 600 & $c_{10}$ \\
Qwen3 & same & $10^{-6}$ & 600 & $c_{3}$ \\
\addlinespace[2pt]
\multicolumn{5}{@{}l}{\emph{\voxelfm{}}} \\
DistilGPT-2 & same & $3\cdot10^{-6}$ & 600 & $c_{6}$ \\
Gemma-3 & same & $5\cdot10^{-7}$ & 600 & $c_{3}$ \\
SmolLM2 & same & $10^{-6}$ & 600 & $c_{3}$ \\
Qwen3 & same & $5\cdot10^{-7}$ & 600 & $c_{7}$ \\
\bottomrule
\end{tabular}}
{\scriptsize Shared: GRPO on 10,001 reports, those with at least two positive findings drawn twice as often; 16 scans $\times$ 8 samples per step, temperature 1.0, top-$p$ 0.8, at most
1,200 new tokens; clip 0.2; Kullback--Leibler penalty 0.01; group-normalized advantages; the reward of
\sectionref{sec:method}; classifier set aside; encoder trained at learning rate $10^{-6}$ with layer-wise decay 0.9;
checkpoints every 50 steps; the pick is the earliest checkpoint within 0.005 of the best development CT F1.\par}
\end{table}

\paragraph{Reward.} The reward is \equationref{eq:reward} (\sectionref{sec:method}). $F_2$ is 1 if both finding sets
are empty. The quality factor is $q = g\,w(r)$, with $g = 0$ for empty or off-region text and 1 otherwise, and $w(r)$ the
length factor of the ratio $r$ of generated to reference words: $r/0.7$ below 0.7, $\max(0, 1-(r-1.5))$ above 1.5 and 1
otherwise. The degeneration term is $d = 0.5\,\mathbf{1}_{\mathrm{loop}} + 0.3\,\mathbf{1}_{\mathrm{template}} +
\max(0, \rho - 0.1)$, where $\mathbf{1}_{\mathrm{loop}}$ marks a looping report, $\mathbf{1}_{\mathrm{template}}$ a
longest-common-subsequence overlap of at least 0.9 with a template report, and $\rho$ the share of word 4-grams that
repeat an earlier one. The excess is $e = \max(0, A(\hat y) - A(y) - 1)$, where $A$ counts the sentences that assert a
finding (at least 3 words, not a ``:'' or ``;'' lead-in, and no negation or normal cue) in $\hat y$ and in the
reference $y$.

\paragraph{GRPO.} Every run is reported at 600 steps with a constant policy learning rate between $5\cdot10^{-7}$ and
$3\cdot10^{-6}$ (\tableref{tab:app-rl}). Sampling uses temperature 1.0 and top-$p$ 0.8 with at most 1,200 new tokens; the
objective clips at 0.2, the Kullback--Leibler penalty is 0.01, and checkpoints are saved every 50 steps. We report the
earliest checkpoint whose development CT F1 lies within 0.005 of the run's best.

\section{From SFT to GRPO}
\label{app:sftrl}

\begin{table}[t]
\floatconts{tab:sftrl}
{\caption{SFT and GRPO results of each encoder--decoder pair; $\Delta$: GRPO minus SFT; positives: findings stated per report (reference reports: 3.47); classifier: the auxiliary classifier read from the image features, macro AUC-ROC and macro F1 at thresholds chosen on the development split (SFT only).}}
{\footnotesize\setlength{\tabcolsep}{4pt}%
\begin{tabular*}{\linewidth}{@{}l@{\extracolsep{\fill}}ccc ccc cc@{}}
\toprule
 & \multicolumn{3}{c}{CT F1 $\uparrow$} & \multicolumn{3}{c}{sER $\downarrow$} & \multicolumn{2}{c}{Recall $\uparrow$} \\
\cmidrule(lr){2-4}\cmidrule(lr){5-7}\cmidrule(l){8-9}
Decoder & SFT & GRPO & $\Delta$ & SFT & GRPO & $\Delta$ & SFT & GRPO \\
\midrule
\multicolumn{9}{@{}l}{\emph{\spectre{}}} \\
DistilGPT-2 & 0.573 & 0.594 & +0.022 & \best{1.538} & 1.391 & $-$0.147 & 0.579 & 0.675 \\
Gemma-3 & 0.574 & \best{0.607} & +0.033 & 1.551 & \best{1.363} & $-$0.188 & 0.561 & \best{0.711} \\
SmolLM2 & 0.539 & 0.585 & \best{+0.046} & 1.656 & 1.398 & \best{$-$0.258} & 0.523 & 0.709 \\
Qwen3 & \best{0.585} & 0.595 & +0.011 & 1.556 & 1.428 & $-$0.128 & \best{0.602} & 0.694 \\
\addlinespace[2pt]
\multicolumn{9}{@{}l}{\emph{\voxelfm{}}} \\
DistilGPT-2 & 0.542 & 0.558 & +0.016 & 1.545 & \best{1.415} & \best{$-$0.130} & 0.537 & 0.633 \\
Gemma-3 & 0.558 & 0.584 & \best{+0.026} & \best{1.527} & 1.437 & $-$0.090 & 0.544 & 0.631 \\
SmolLM2 & 0.532 & 0.539 & +0.007 & 1.626 & 1.619 & $-$0.007 & 0.509 & 0.569 \\
Qwen3 & \best{0.569} & \best{0.589} & +0.020 & 1.560 & 1.430 & \best{$-$0.130} & \best{0.576} & \best{0.708} \\
\bottomrule
\end{tabular*}\par\vspace{6pt}
\begin{tabular*}{\linewidth}{@{}l@{\extracolsep{\fill}}cc cc cc@{}}
\toprule
 & \multicolumn{2}{c}{Precision $\uparrow$} & \multicolumn{2}{c}{Positives} & \multicolumn{2}{c}{Classifier (SFT)} \\
\cmidrule(lr){2-3}\cmidrule(lr){4-5}\cmidrule(l){6-7}
Decoder & SFT & GRPO & SFT & GRPO & AUC $\uparrow$ & F1 $\uparrow$ \\
\midrule
\multicolumn{7}{@{}l}{\emph{\spectre{}}} \\
DistilGPT-2 & 0.589 & \best{0.545} & 3.60 & 4.66 & 0.871 & 0.606 \\
Gemma-3 & \best{0.622} & 0.540 & 3.35 & 4.89 & \best{0.873} & \best{0.610} \\
SmolLM2 & 0.587 & 0.507 & 3.25 & 5.27 & 0.863 & 0.593 \\
Qwen3 & 0.582 & 0.528 & 3.80 & 4.86 & 0.865 & 0.596 \\
\addlinespace[2pt]
\multicolumn{7}{@{}l}{\emph{\voxelfm{}}} \\
DistilGPT-2 & 0.589 & 0.523 & 3.38 & 4.56 & 0.866 & 0.597 \\
Gemma-3 & \best{0.613} & \best{0.565} & 3.30 & 4.18 & \best{0.872} & \best{0.609} \\
SmolLM2 & 0.601 & 0.552 & 3.19 & 4.00 & 0.860 & 0.590 \\
Qwen3 & 0.577 & 0.514 & 3.56 & 5.06 & 0.870 & 0.601 \\
\bottomrule
\end{tabular*}}
{\scriptsize Bold: best of our models per column and encoder.\par}
\end{table}

\tableref{tab:sftrl} lists the SFT and GRPO rows of both encoders. GRPO lowers sER and raises CT F1 and recall for
every encoder--decoder pair, and it raises the findings stated per report above the 3.47 of the references. The
auxiliary classifier, trained only during SFT, reads the 18 findings from the image features at a macro AUC-ROC of
0.86 to 0.87.

\section{Paired comparisons with \nv}
\label{app:paired}

\begin{table}[htbp]
\floatconts{tab:app-paired}
{\caption{Paired differences from \nv (ours $-$ \nv) for the GRPO models of both encoders, with 95\% intervals from 2,000 bootstrap resamples of the 1,304 test patients.}}
{\footnotesize\setlength{\tabcolsep}{6pt}%
\begin{tabular}{@{}l cc@{}}
\toprule
Decoder & $\Delta$sER $\downarrow$ [95\% CI] & $\Delta$CT F1 $\uparrow$ [95\% CI] \\
\midrule
\multicolumn{3}{@{}l}{\emph{\spectre{}}} \\
DistilGPT-2 & $-$0.032 [$-$0.077, +0.011] & $-$0.034 [$-$0.048, $-$0.020] \\
Gemma-3 & \best{$-$0.061 [$-$0.112, $-$0.010]} & \best{$-$0.022 [$-$0.035, $-$0.008]} \\
SmolLM2 & $-$0.025 [$-$0.078, +0.024] & $-$0.044 [$-$0.058, $-$0.031] \\
Qwen3 & +0.004 [$-$0.044, +0.053] & $-$0.034 [$-$0.046, $-$0.020] \\
\addlinespace[2pt]
\multicolumn{3}{@{}l}{\emph{\voxelfm{}}} \\
DistilGPT-2 & \best{$-$0.009 [$-$0.057, +0.039]} & $-$0.071 [$-$0.084, $-$0.057] \\
Gemma-3 & +0.014 [$-$0.034, +0.059] & $-$0.045 [$-$0.059, $-$0.031] \\
SmolLM2 & +0.196 [+0.144, +0.246] & $-$0.090 [$-$0.105, $-$0.076] \\
Qwen3 & +0.007 [$-$0.044, +0.053] & \best{$-$0.040 [$-$0.053, $-$0.026]} \\
\bottomrule
\end{tabular}}
{\scriptsize Bold: best of our models per column and encoder.\par}
\end{table}

Each interval resamples the 1,304 test patients 2,000 times, scores both systems on the same resample and takes the
2.5th and 97.5th percentiles of the difference (\tableref{tab:app-paired}). With \spectre, Gemma-3 lies significantly
below \nv on sER and no decoder lies above it. Our models miss slightly more significant findings than \nv (sFN $+0.09$
to $+0.17$ per report) and, except SmolLM2 on \voxelfm, state fewer false ones (sFP $-0.08$ to $-0.19$); \nv leads on
CT F1.

\section{RadMatch errors by significance tier}
\label{app:radmatch}

\begin{table}[htbp]
\floatconts{tab:app-radmatch}
{\caption{RadMatch errors per report by significance tier on the 3,002 test reports (lower is better). Missed and false
findings per report; tiers are nested, the significant tier gives sER, and triage holds the critical and urgent
findings.}}
{\footnotesize\setlength{\tabcolsep}{7pt}%
\begin{tabular}{@{}l cc cc cc@{}}
\toprule
 & \multicolumn{2}{c}{All tiers} & \multicolumn{2}{c}{Significant (sER)} & \multicolumn{2}{c}{Triage} \\
\cmidrule(lr){2-3}\cmidrule(lr){4-5}\cmidrule(l){6-7}
Decoder & Missed & False & Missed & False & Missed & False \\
\midrule
\multicolumn{7}{@{}l}{\emph{\spectre{}, SFT}} \\
DistilGPT-2 & 2.987 & 0.932 & 1.221 & 0.317 & 0.462 & 0.072 \\
Gemma-3 & 3.021 & 0.884 & 1.251 & 0.300 & 0.469 & 0.070 \\
SmolLM2 & 3.153 & 0.869 & 1.251 & 0.404 & 0.471 & 0.089 \\
Qwen3 & 2.908 & 1.163 & 1.192 & 0.364 & 0.462 & 0.083 \\
\addlinespace[2pt]
\multicolumn{7}{@{}l}{\emph{\spectre{}, GRPO}} \\
DistilGPT-2 & 2.850 & \best{0.875} & \best{1.133} & 0.258 & \best{0.407} & 0.071 \\
Gemma-3 & \best{2.717} & 0.971 & 1.155 & 0.208 & 0.436 & \best{0.057} \\
SmolLM2 & 2.908 & 1.005 & 1.201 & \best{0.198} & 0.457 & 0.083 \\
Qwen3 & 2.728 & 1.081 & 1.172 & 0.256 & 0.445 & 0.079 \\
\addlinespace[2pt]
\multicolumn{7}{@{}l}{\emph{\voxelfm{}, SFT}} \\
DistilGPT-2 & 2.981 & 1.001 & 1.258 & 0.287 & 0.477 & 0.053 \\
Gemma-3 & 3.028 & 0.868 & 1.273 & 0.253 & 0.483 & 0.058 \\
SmolLM2 & 3.169 & 0.830 & 1.282 & 0.344 & 0.463 & 0.073 \\
Qwen3 & 2.935 & 1.057 & 1.199 & 0.361 & 0.456 & 0.064 \\
\addlinespace[2pt]
\multicolumn{7}{@{}l}{\emph{\voxelfm{}, GRPO}} \\
DistilGPT-2 & 2.926 & \best{0.876} & 1.149 & \best{0.266} & \best{0.437} & 0.072 \\
Gemma-3 & 2.917 & 0.916 & 1.167 & 0.270 & 0.438 & \best{0.050} \\
SmolLM2 & 3.130 & 0.939 & 1.204 & 0.415 & \best{0.437} & 0.075 \\
Qwen3 & \best{2.618} & 1.124 & \best{1.122} & 0.308 & 0.450 & 0.072 \\
\midrule
\nv & 2.478 & 0.988 & 1.035 & 0.389 & 0.344 & 0.120 \\
\bottomrule
\end{tabular}}
{\scriptsize Bold: best of our GRPO models per column and encoder.\par}
\end{table}
\begin{table}[ht]
\floatconts{tab:app-tiersize}
{\caption{Reference findings per RadMatch tier in the 3,002 test reports.}}
{\small\setlength{\tabcolsep}{8pt}%
\begin{tabular}{@{}l rrr@{}}
\toprule
Tier & Findings & Per report & Reports with one or more \\
\midrule
Critical & 30 & 0.01 & 26 (0.9\%) \\
Urgent & 1,672 & 0.56 & 1,144 (38\%) \\
Notable & 3,242 & 1.08 & 1,350 (45\%) \\
\addlinespace[2pt]
Significant (sER) & 4,944 & 1.65 & 1,906 (63\%) \\
Routine & $\approx$30,000 & $\approx$10 & 2,988 (99.5\%) \\
\bottomrule
\end{tabular}}
{\scriptsize Significant-tier counts are the same in every run; routine counts vary slightly with the matching (9.7 to 10.5 per report).\par}
\end{table}

GRPO lowers missed findings in every tier for every model (\tableref{tab:app-radmatch}). On significant findings,
seven of our eight GRPO models lie within 1\% of \nv or below it; over all tiers \nv makes fewer errors, a gap that
comes mostly from routine findings. \tableref{tab:app-tiersize} gives the size of each tier in the references: a report holds 1.65 significant findings
on average, mostly notable (1.08) and urgent (0.56), and 63\% of reports hold at least one. The critical tier holds 30
findings in 26 reports, too few to compare.

\section{Classifier ablation and training stability}
\label{app:noaux}

\begin{table}[htbp]
\floatconts{tab:app-noaux}
{\caption{With and without the auxiliary classifier. CT F1 / sER of each encoder--decoder pair with and without the classifier loss, which only SFT uses; sER rounded to two decimals.}}
{\footnotesize\setlength{\tabcolsep}{6pt}%
\begin{tabular}{@{}l cc cc@{}}
\toprule
 & \multicolumn{2}{c}{SFT: CT F1 $\uparrow$ / sER $\downarrow$} & \multicolumn{2}{c}{GRPO: CT F1 $\uparrow$ / sER $\downarrow$} \\
\cmidrule(lr){2-3}\cmidrule(l){4-5}
Decoder & With classifier & Without & With classifier & Without \\
\midrule
\multicolumn{5}{@{}l}{\emph{\spectre{}}} \\
DistilGPT-2 & 0.573 / \best{1.54} & 0.559 / 1.61 & 0.594 / 1.39 & \best{0.599} / 1.41 \\
Gemma-3 & 0.574 / 1.55 & 0.540 / \best{1.49} & \best{0.607} / \best{1.36} & 0.561 / \best{1.39} \\
SmolLM2 & 0.539 / 1.66 & \best{0.571} / 1.63 & 0.585 / 1.40 & 0.584 / 1.43 \\
Qwen3 & \best{0.585} / 1.56 & 0.563 / 1.56 & 0.595 / 1.43 & 0.587 / 1.40 \\
\addlinespace[2pt]
\multicolumn{5}{@{}l}{\emph{\voxelfm{}}} \\
DistilGPT-2 & 0.542 / 1.55 & \best{0.554} / 1.56 & 0.558 / \best{1.42} & 0.561 / \best{1.44} \\
Gemma-3 & 0.558 / \best{1.53} & 0.519 / \best{1.52} & 0.584 / 1.44 & 0.552 / \best{1.44} \\
SmolLM2 & 0.532 / 1.63 & 0.525 / 1.67 & 0.539 / 1.62 & \best{0.570} / 1.49 \\
Qwen3 & \best{0.569} / 1.56 & 0.544 / 1.54 & \best{0.589} / 1.43 & 0.564 / 1.49 \\
\bottomrule
\end{tabular}}
{\scriptsize Bold: best of our models per column and encoder, for CT F1 and sER separately.\par}
\end{table}

\begin{figure}[htbp]
\floatconts{fig:app-rl}
{\caption{GRPO reward and KL divergence to the SFT policy per step, for the GRPO runs reported in
\tableref{tab:main}, on \spectre. Each run starts from its SFT model and sets the classifier aside. Thick lines are moving averages over 30 (reward) and 10 (KL) steps; dots mark the
checkpoint selected on the development set. SmolLM2 is shown for steps 1--600.}}
{\includegraphics[width=\linewidth]{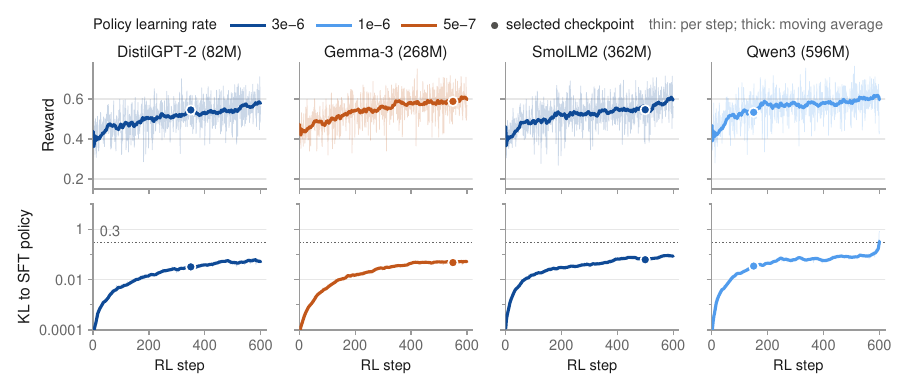}}
\end{figure}

\paragraph{Ablation.} The runs without the classifier drop its loss from SFT and otherwise follow the recipe, with
policy learning rates of $3\cdot10^{-6}$ (DistilGPT-2, SmolLM2) and $10^{-6}$ (Gemma-3, Qwen3). The classifier raises
the SFT CT F1 of six of the eight pairs, and after GRPO it adds 2.5 to 4.6 CT F1 points for Gemma-3 on both encoders
and Qwen3 on \voxelfm. sER after GRPO ends within 0.07 of the runs with the classifier, except SmolLM2 on \voxelfm
(0.13 lower without it). For Gemma-3 and Qwen3 on \spectre, \tableref{tab:app-noaux} reports the better of two runs.

\paragraph{Training stability.} \figureref{fig:app-rl} shows the GRPO curves of the \spectre runs in \tableref{tab:main}:
the KL divergence stays at or below about 0.1 for DistilGPT-2, Gemma-3 and SmolLM2, and Qwen3 drifts only after step
580, well after its development pick. Higher policy learning rates destabilize Gemma-3 and Qwen3, so Gemma-3 runs at
$5\cdot10^{-7}$ and Qwen3 at $10^{-6}$ or $5\cdot10^{-7}$ (\tableref{tab:app-rl}).

\section{Per-finding CT F1}
\label{app:perlabel}

\begin{table}[htbp]
\floatconts{tab:app-perlabel}
{\caption{Per-finding CT F1 of the GRPO models with \spectre in \tableref{tab:main,tab:sftrl} (SFT with the classifier, then GRPO) and of \nv. Prevalence: share of test reports with the finding; the last column takes the best of our four models per finding.}}
{\footnotesize\setlength{\tabcolsep}{4pt}\def\rh#1{\rotatebox{90}{#1}}%
\begin{tabular}{@{}l c c cccc c@{}}
\toprule
 & & & \multicolumn{4}{c}{\spectre} & \\
\cmidrule(lr){4-7}
Finding & \rh{Prevalence} & \rh{\nv} & \rh{DistilGPT-2} & \rh{Gemma-3} & \rh{SmolLM2} & \rh{Qwen3} & \rh{\shortstack[l]{Best ours\\$-$ \nv}} \\
\midrule
Medical material & 0.102 & 0.718 & \best{0.665} & 0.655 & 0.659 & 0.662 & $-$0.053 \\
Arterial wall calcification & 0.284 & 0.789 & 0.779 & \best{0.791} & 0.789 & 0.767 & +0.002 \\
Cardiomegaly & 0.105 & 0.619 & \best{0.640} & 0.627 & 0.622 & 0.609 & +0.021 \\
Pericardial effusion & 0.072 & 0.619 & 0.619 & \best{0.622} & 0.599 & 0.533 & +0.003 \\
Coronary calcification & 0.252 & 0.774 & 0.768 & \best{0.769} & \best{0.769} & 0.759 & $-$0.005 \\
Hiatal hernia & 0.139 & 0.632 & 0.531 & \best{0.546} & 0.359 & 0.529 & $-$0.086 \\
Lymphadenopathy & 0.257 & 0.567 & 0.544 & \best{0.568} & 0.530 & 0.558 & +0.001 \\
Emphysema & 0.197 & 0.583 & \best{0.555} & 0.546 & 0.523 & 0.522 & $-$0.028 \\
Atelectasis & 0.235 & 0.624 & 0.544 & \best{0.564} & 0.533 & 0.560 & $-$0.060 \\
Lung nodule & 0.450 & 0.737 & \best{0.658} & 0.651 & 0.653 & 0.654 & $-$0.079 \\
Lung opacity & 0.392 & 0.740 & \best{0.745} & 0.741 & 0.744 & 0.728 & +0.005 \\
Fibrotic sequela & 0.274 & 0.574 & 0.499 & \best{0.537} & 0.514 & 0.501 & $-$0.037 \\
Pleural effusion & 0.123 & 0.864 & 0.847 & 0.840 & 0.840 & \best{0.854} & $-$0.010 \\
Mosaic attenuation & 0.082 & 0.503 & 0.458 & \best{0.494} & 0.443 & 0.468 & $-$0.009 \\
Peribronchial thickening & 0.116 & 0.388 & 0.380 & \best{0.477} & 0.425 & 0.447 & +0.089 \\
Consolidation & 0.193 & 0.697 & 0.661 & \best{0.688} & 0.634 & 0.672 & $-$0.009 \\
Bronchiectasis & 0.109 & 0.487 & 0.413 & 0.439 & \best{0.460} & 0.444 & $-$0.027 \\
Septal thickening & 0.082 & 0.419 & 0.393 & 0.369 & 0.426 & \best{0.447} & +0.028 \\
\midrule
Macro &  & 0.630$^{a}$ & 0.594 & \best{0.607} & 0.585 & 0.595 &  \\
Macro, \nv{}$^{b}$ &  & 0.592 &  &  &  &  &  \\
\bottomrule
\end{tabular}}
{\scriptsize All values are CT F1 $\uparrow$; short finding names. Bold: best of our models per finding. $^{a}$\,Scored on the findings and impression of the \nv reports; \tableref{tab:main} scores the whole report (0.629). $^{b}$\,Published value~\citep{myronenko2026nvreasonct}.\par}
\end{table}

\nv leads on 12 to 16 of the 18 findings per model (\tableref{tab:app-perlabel}), with the largest gaps on hiatal
hernia and lung nodule. On lung nodule our models call the finding in 76 to 85\% of test reports against a prevalence
of 45\%, trading precision (0.50 to 0.52 against 0.70) for recall (0.88 to 0.94 against 0.78).

\section{Compute}
\label{app:compute}

\begin{table}[htbp]
\floatconts{tab:app-cost}
{\caption{Detailed cost of our models and of \nv. Pairs of values: with \spectre{} / \voxelfm{}; FLOPs are analytic counts,
and peak memory is measured on one H200 GPU. Training GPU-hours and seconds per report are in \figureref{fig:size}b.}}
{\footnotesize\setlength{\tabcolsep}{3pt}\def\hh#1#2{\begin{tabular}[b]{@{}c@{}}#1\\#2\end{tabular}}%
\resizebox{\ifdim\width>\linewidth\linewidth\else\width\fi}{!}{%
\begin{tabular}{@{}l cccc c@{}}
\toprule
 & \multicolumn{4}{c}{Ours} & \nv \\
\cmidrule(lr){2-5}\cmidrule(l){6-6}
Language model & DistilGPT-2 & \hh{Gemma-3-}{270M} & \hh{SmolLM2-}{360M} & \hh{Qwen3-}{0.6B} & \hh{Qwen3.5-}{4B} \\
\midrule
Cross-attention parameters & 14M & 30M & 79M & 176M & none \\
Trained parameters & 0.45B\,/\,0.23B & 0.65B\,/\,0.42B & 0.81B\,/\,0.58B & 1.14B\,/\,0.91B & 4.35B \\
\midrule
Training EFLOPs & 5.3\,/\,5.3 & 5.6\,/\,5.7 & $\le$7.6\,/\,$\le$7.7$^{u}$ & 8.8\,/\,8.8 & 236--1{,}480$^{*}$ \\
\quad \% of \nv, high--low estimate & 0.4--2.3 & 0.4--2.4 & 0.5--3.3 & 0.6--3.7 & 100 \\
\midrule
Inference TFLOPs per report & 10.5\,/\,11.4 & 10.8\,/\,11.6 & 11.5\,/\,12.3 & 13.2\,/\,14.1 & 131 \\
\quad Encoder TFLOPs per report & 10.11\,/\,10.97 & 10.11\,/\,10.97 & 10.11\,/\,10.97 & 10.11\,/\,10.97 & 14.55 \\
\quad of which language model & 0.37\,/\,0.38 & 0.64\,/\,0.63 & 1.35\,/\,1.37 & 3.13\,/\,3.16 & 117 \\
Peak GPU memory, GB (\spectre) & $\le$3.3 & $\le$4.4 & $\le$5.5 & $\le$8.6 & 12.2 \\
\bottomrule
\end{tabular}}}
{\scriptsize Trained: every module SFT updates (LM, cross-attention, projector, grid-position embedding, classifier,
encoder); \nv: the 4.35B of its CT pathway (model card). \nv training
FLOPs: range over its unpublished SFT epochs and GRPO steps. Inference rows: runs without the classifier.
$^{u}$\,Upper bound, counted over 1,200 GRPO steps. $^{*}$\,Estimate.\par}
\end{table}

\paragraph{Inference compute.} We count forward FLOPs analytically, following \citet{kaplan2020scaling}: each weight
costs 2 FLOPs per token it touches, and attention adds $4\,n_{\mathrm{ctx}}d_{\mathrm{attn}}$ per layer and token, twice the $2\,n_{\mathrm{ctx}}d_{\mathrm{attn}}$ of \citeauthor{kaplan2020scaling}, to include the attention-weighted sum over the values, with
$n_{\mathrm{ctx}}$ the keys actually attended; encoders are counted at their real token layout, and output lengths are
the measured means on the 3{,}002 test scans. \nv needs 117\,TFLOPs on the language-model
side and 131\,TFLOPs per report in total; the prefill of its 13{,}824 image tokens through its
language model makes up 97\% of its language-model compute. Our language-model side needs 0.37--3.2\,TFLOPs
(0.3--2.7\%), and the full pipeline 10.5--14.1\,TFLOPs (8--11\%), of which the 3D encoder makes up 76--97\% (10.11\,TFLOPs with \spectre and
10.97 with \voxelfm; \tableref{tab:app-cost}). Since our
decoding is bound by memory bandwidth and the prefill of \nv by compute, we also measure wall-clock time on one H200
GPU at batch 1 with greedy decoding, on the same 50 test scans: our four decoders on \spectre take
1.59, 7.30, 8.63 and 9.39\,s per report (DistilGPT-2, Gemma-3, SmolLM2, Qwen3) and \nv 18.67\,s, so our models write a
report 2.0 to 11.8 times faster; \tableref{tab:app-cost} gives their peak GPU memory.

\paragraph{Training compute.} Every model in \tableref{tab:main} trains on a single node of eight H200 GPUs and costs
27--61 GPU-hours, measured from the job records (SmolLM2: GRPO hours prorated to 600 steps). \nv
trains on 128 H100 GPUs and publishes no training time, so we compare analytic training FLOPs, counted with the rules
above and three forward passes per trained token, encoder included and encoder pretraining excluded. Our models need
5.3--8.8\,EFLOPs and \nv 236--1{,}480\,EFLOPs, depending on its unpublished number of SFT epochs, GRPO steps and
completion lengths: our training uses 2.3--3.7\% of the compute of \nv under the assumptions most favorable to \nv, and
0.4--0.6\% under the high estimate (\tableref{tab:app-cost}).

\paragraph{Training cost estimates.} \figureref{fig:size}b reports GPU-hours in H100 equivalents. Our measured H200
hours count 1:1, since both GPUs share the 989\,TFLOP/s dense BF16 peak. For the systems that publish no training time
we convert analytic training FLOPs into H100-hours at an assumed model-FLOPs utilization of 35\% for supervised passes
and 10\% for GRPO; these values are estimates ($^{*}$). For \nv we take a medium schedule between the low and high
cases (two SFT epochs over its 550k examples with 500 text tokens each, and 1{,}000 GRPO steps of 16 prompts with 16
completions of 600 tokens): 573\,EFLOPs, or 734 H100-hours. For \citet{lee2026perceptionreport}, who fine-tune all
parameters of Qwen3-VL-8B for 2.2 epochs (our estimate) over 47{,}118 reconstructions, the estimate is 225\,EFLOPs, or 181
H100-hours. Its latency of 36.3\,s per report is also an estimate: the prefill and per-token decoding time measured
for \nv on the H200, scaled by language-model size (8.19B against 4.21B).
\section{Qualitative examples}
\label{app:examples}

\begin{figure}[p]
\floatconts{fig:qual}
{\caption{Reports for two test scans where Ours (\spectre) makes one significant error fewer than \nv, graded by RadMatch. Ours: \mbox{Gemma-3-270M} from our best Gemma-3 run on each encoder.}}
{\qualfigure{%
\noindent\makebox[\linewidth][c]{Significant findings:\enspace\qualswatch{qualmatch}{qualmatchedge}~matched\quad\qualswatch{qualfalse}{qualfalseedge}~false\quad\qualmissed{missed}\quad\qualswatch{qualref}{qualrefedge}~in the reference\qquad Tier:~C~critical, U~urgent, N~notable}
\qualrowlabel{First draw}{valid\_1052\_a\_1}
\qualcells
{\qualheadd{Reference}{}{1 significant finding}
Trachea and both main bronchi are open and no obstructive pathology is detected. \qualref{Heart size was slightly increased.}\qualtier{N} Heart contours have a natural appearance. \qualgap When examined in the lung parenchyma window; Aeration of both lung parenchyma is normal and no nodular or infiltrative lesion is detected in the lung parenchyma. \qualgap}
{\qualheadd{Ours (\spectre)}{sER 1}{Gemma-3-270M decoder}
\qualsec{Lungs and airways} Trachea and both main bronchi are open. Millimetric nonspecific nodules in both lungs. \qualsec{Heart and pericardium} Heart contour and size are normal. No pericardial effusion was detected. \qualtrimshort\qualnote{\qualmissed{Missed: Heart size was slightly increased (N; reported as normal).}}}
{\qualheadd{Ours (\voxelfm)}{sER 1}{Gemma-3-270M decoder}
\qualsec{Lungs and airways} Trachea and both main bronchi are open. Ventilation of both lungs is normal and no mass or infiltrative lesion was detected in both lungs. There are millimetric nonspecific nodules in both lungs. \qualsec{Heart and pericardium} Heart contour and size are normal. No pericardial effusion was detected. \qualsec{Great vessels} Millimetric atheroma plaques are observed in the aorta. The widths of the mediastinal main vascular structures are normal. \qualtrimshort\qualnote{\qualmissed{Missed: Heart size was slightly increased (N; reported as normal).}}}
{\qualheadd{\nv}{sER 2}{4.2B-parameter LM}
\qualsec{Lungs and airways} Trachea and both main bronchi are open. There is no obstructive pathology in the trachea and both main bronchi. \qualfalse{There are em\-phy\-se\-ma\-tous changes in both lungs.}\qualtier{N} There is no mass or infiltrative lesion in both lungs. \qualsec{Heart and pericardium} Heart contour and size are normal. No pericardial effusion. \qualtrimshort\qualnote{\qualmissed{Missed: Heart size was slightly increased (N; reported as normal).}}}
\qualrowlabel{Second draw}{valid\_1242\_a\_1}
\qualcells
{\qualheadd{Reference}{}{2 significant findings}
Trachea, both main bronchi are open. Mediastinal main vascular structures, heart contour, size are normal. \qualgap \qualref{When examined in the lung parenchyma win\-dow; Pe\-riph\-eral weighted nodu\-lar ground glass den\-si\-ties are ob\-served in both lungs.}\qualtier{N} \qualref{In addition, a semisolid nod\-ule with a size of 6.}\qualtier{N} Mild sclerotic changes are observed in T9-10 vertebral endplates.}
{\qualheadd{Ours (\spectre)}{sER 1}{Gemma-3-270M decoder}
\qualsec{Lungs and airways} Trachea and both main bronchi are open. \qualmatch{Peripheral and cen\-trally lo\-cated ground-glass and con\-sol\-i\-da\-tions and lin\-ear pleu\-ro\-parenchy\-mal se\-que\-lae changes are ob\-served in both lungs, more promi\-nently in the lower lobes and peripheral areas.}\qualtier{N} Millimetric nonspecific nodules are observed in both lungs. \qualsec{Heart and pericardium} Heart contour and size are normal. No pericardial effusion was detected. \qualtrimshort\qualnote{\qualmissed{Missed: A semisolid nodule measuring 6 mm (N; major error in appearance, extent, measurement).}}}
{\qualheadd{Ours (\voxelfm)}{sER 1}{Gemma-3-270M decoder}
\qualsec{Lungs and airways} Trachea and both main bronchi are open. \qualmatch{Ground-glass appearances and con\-sol\-i\-da\-tions and mil\-li\-met\-ric nod\-ules are ob\-served in the lower lobe of the left lung and the mid\-dle lobe of the right lung, es\-pe\-cially in the peripheral areas.}\qualtier{N} \qualsec{Heart and pericardium} Heart contour and size are normal. No pericardial effusion was detected. \qualtrimshort\qualnote{\qualmissed{Missed: A semisolid nodule measuring 6 mm (N; major error in location, measurement).}}}
{\qualheadd{\nv}{sER 2}{4.2B-parameter LM}
\qualsec{Lungs and airways} Trachea and both main bronchi are open. Multilobar, peripheral, subpleural and dorsal ground-glass lesions are observed in both lungs. Viral pneumonias are considered in the etiology of the findings, and Covid-19 pneumonia cannot be excluded. Tiny nonspecific nodules are observed in both lungs. \qualsec{Heart and pericardium} Normal heart size. No pericardial effusion. \qualtrimshort\qualnote{\qualmissed{Missed: A semisolid nodule measuring 6 mm (N; major error in appearance, extent, measurement); Peripheral weighted nodular ground glass densities in both lungs (N; major error in diagnosis).}}}
}}
\end{figure}

\figureref{fig:qual} shows reports of Gemma-3-270M from our best Gemma-3 runs, trained without the auxiliary classifier
(\appendixref{app:noaux}), on \spectre (test sER 1.337) and on \voxelfm (1.435), next to \nv (1.423).
We drew the two scans at random among test scans where Ours (\spectre) makes one significant error fewer than \nv,
with a reference of at most 150 words and at least one significant finding.
In both, our two models miss one significant finding and report nothing false. \nv misses the same
finding and adds one false finding (emphysema on the first draw), or, on the second draw, also misses the ground-glass
densities that both of our models report.

In \figureref{fig:qual}, report texts are the chest-only texts RadMatch scored. RadMatch's verdict on significant
findings (critical, urgent or notable) is marked in the text: \qualmatch{green} marks a significant finding that matches
the reference, \qualfalse{red} marks a false significant finding, and missed significant findings are listed under each
report in \qualmissed{gray italics}; a finding counts as missed when it is absent, reported as normal, or reported with a
major attribute error. Superscript letters give the tier (C critical, U urgent, N notable). In the generated reports,
sections other than the lungs and the heart that state only normal findings are trimmed and marked; in the references,
some sentences that state only normal findings are cut to [\ldots] for space.

\end{document}